\documentclass[11pt]{article} 

\usepackage{graphicx}
\usepackage{booktabs}
\usepackage{algorithm}
\usepackage{algpseudocode}
\usepackage[T1]{fontenc}
\usepackage{lmodern}
\usepackage[flushleft]{threeparttable}
\usepackage[hidelinks]{hyperref} %
\hypersetup{hidelinks}
\usepackage{multirow}
\usepackage{longtable}
\usepackage[margin=3cm]{geometry} %
\usepackage{amsmath}
\usepackage{authblk}
\usepackage{caption}
\usepackage{cite}

\title{Loss Landscape Analysis library version 1.3: embedding
distribution analysis metrics}
\author[1,*]{Nikita Gabdullin}
\affil[1]{Joint Stock ``Research and production company ``Kryptonite'' \authorcr
E-mail: n.gabdullin@kryptonite.ru}
\affil[*]{corresponding author}
\date{}
\begin{document}

    \captionsetup[table]{labelformat={default},labelsep=period,name={Table}}

    \maketitle

    \begin{abstract}
        Generalization of neural networks (NN) is vital for
        their industrial applications. Whereas empirical rules for high
        generalization training methods do exist, there is still no
        well-established methodology. It has been shown that curvature of loss
        landscapes and properties of NN Hessian can provide important insights
        into NN generalization. Loss Landscape Analysis (LLA) is a PyTorch
        library which facilitates visualization and analysis of loss landscapes
        and Hessian of NNs, with emphasis on generalization criteria evaluation.
        However, there are cases when geometry analysis cannot explain
        generalization behavior, which is often caused by misalignment between
        existing and real class cluster distributions under domain shift
        (dataset change). To address this issue, four embedding distribution
        analysis metrics are included in the latest LLA 1.3 update. Tests
        performed using different checkpoints of ViT-S model trained on CINIC-10
        dataset clearly show that generalization gap starts growing when train
        and test embedding distributions start diverging. Furthermore, the
        analysis of two ViT-S models similarly trained on ImageNet-1K shows that
        the higher generalization model exhibits less embedding distribution
        misalignment. Moreover, the analysis of the second model identifies poor
        classifier transfer with well-trained encoder, which is verified by
        classifier retraining with frozen encoder to achieve high accuracy. New
        functions enrich the existing geometry analysis capabilities of the
        library available at:
        \emph{\url{https://github.com/GabdullinN/loss-landscape-analysis}}.
    \end{abstract}

    
    \section{Introduction}\label{introduction}

Generalization in neural networks (NNs) is an important topic in modern
machine learning (ML). It is widely assumed that strong generalization
can be achieved by training NNs on large, possibly augmented, datasets
that capture significant variability in the data~\cite{gensurv}. However,
because there is no guarantee that a model will generalize well, this
approach requires training numerous models across a range of
hyperparameters to obtain satisfactory results, which is computationally
expensive. It has been shown that analyzing the geometry of NN loss
landscapes and properties of NN Hessian can provide important insights
into the training quality and generalization capabilities of NN models.

Loss Landscape Analysis (LLA) is a PyTorch library which can be used to
plot loss landscapes and conduct Hessian analysis of NN models. Prior to
version 1.3 it had two main functions \emph{\textbf{viz\_lla}} and
\emph{\textbf{viz\_esd}}. The former allows to plot loss landscape using
random and deterministic (Hessian, Adam) axes, apply different
normalization techniques~\cite{LLO}, and plot landscapes for specific
layers~\cite{first}. The latter conducts Hessian analysis~\cite{4H, PyH} by computing Hessian eigenvalues, trace,
Hessian Eigenvalue Spectral Density (HESD) histogram and verifying its
type, and by evaluating quantitative metrics \(\mathrm{\Delta}r_{e}\) and
\(\mathrm{\Delta}K_{Hn}\)~\cite{second}. However, analyzing only geometric
NN properties might provide limited information when the geometry is good,
but the arrangement of embeddings in NN latent space (LS) is incorrect.
To address this issue, the latest LLA update to version 1.3 provides
several embedding distribution analysis metrics, which supplement the
existing capabilities of the library.

As a case study we look at two ViT-S~\cite{VT} NN models (hereafter
models) which loss landscapes and HESD are shown in Appendix A. While
loss landscape geometry and Hessian criteria indicate good
generalization, the two models have striking 26\% difference in
generalization accuracy (82\% for the first one and 56\% for the second
one), while the difference in train accuracy is only 5\%. In this paper
we analyze this case through the lens of embedding distributions. We ask
how well clusters of class embeddings are formed, and whether they
remain representative when data changes. Specifically, we show that
train and test embedding distributions are much more similar for the
first model (with high generalization). Further analysis shows that the
second model has representative features (good encoder), yet its
classification layer transfers poorly. This conclusion is verified by
successfully retraining a single fully-connected classification layer
using frozen encoder of the original model (with the original
classification layer removed) to obtain much higher accuracy. The
misalignment between the expected and real positions of clusters, which
is shown to be a measure of generalization gap (the difference between
train and test accuracies), can be studied using functions available in
LLA version 1.3.

The rest of the paper is organized as follows: Section~\ref{distmetrics} discusses the
distribution analysis metrics, Section~\ref{exp} presents experimental results,
and Section~\ref{conclusions} concludes the paper.

\section{Embedding distribution analysis metrics}\label{distmetrics}
\subsection{Procrustes analysis and metrics}\label{proc}

Procrustes analysis allows to assess similarity of two distributions
after optimal rotation and normalization~\cite{proc}. In LLA it can be
performed using \emph{\textbf{orthogonal\_procrustes}} function. Given a
source matrix \(E_{s}\ \in \ R^{N \times n_{d}}\) and a target matrix
\(E_{t}\  \in \ R^{N \times n_{d}}\), where \emph{N} is the number of
elements and \emph{n\textsubscript{d}} is their dimension, we first find
a cross-covariance matrix \emph{K} as

\begin{equation}
    K = {E_{s}}^{\top} E_{t}.
    \label{eq:2.1-1}
\end{equation}

Singular value decomposition (SVD) of \emph{K} is then performed

\begin{equation}
    K = U\Sigma V^{\top},
    \label{eq:2.1-2}
\end{equation}

\noindent where \emph{U}, \emph{V} \(\in \ R^{n_{d} \times n_{d}}\) are orthogonal
matrices and \(\Sigma = diag(\sigma_{1},...,\sigma_{d})\) contains
singular values of \emph{K.} The optimal rotation matrix is

\begin{equation}
    R = U \,\mathrm{diag}\!\left(1, \dots, 1, \det(UV^{\top})\right) V^{\top}
    \label{eq:2.1-3}
\end{equation}

The aligned source matrix is obtained as

\begin{equation}
    {\widetilde{E}}_{s} = E_{s}R.
    \label{eq:2.1-4}
\end{equation}

Two metrics are used to assess how different the two distributions
are even after optimal rotation. The first one is Procrustes residual
which is calculated as Frobenius distance between the aligned source
matrix and the target matrix

\begin{equation}
    P_{res} = \left\| {\widetilde{E}}_{s}\  - \ E_{t} \right\|_{F}.
    \label{eq:2.1-5}
\end{equation}

However, this form is not scale invariant. Its normalized version can be
calculated as

\begin{equation}
    P_{res} = \ \frac{\left\| {\widetilde{E}}_{s}\  - \ E_{t} \right\|_{F}}{\left\| E_{t} \right\|_{F}}.
    \label{eq:2.1-6}
\end{equation}

It is highly advised to use normalized version of
\emph{P\textsubscript{res}} since it allows to obtain results bound to
[0,1] range which are comparable across different models and
datasets. It should be noted that LLA always uses normalization by
default. The second parameter is the mean cosine similarity between
vectors (corresponding rows) of aligned source and target matrices

\begin{equation}
    P_{\cos}\  = \ \frac{1}{N}\sum_{i = 1}^{N}\frac{\left\langle {\widetilde{e}}_{si},e_{ti} \right\rangle}{\left\| {\widetilde{e}}_{si} \right\|\left\| e_{ti} \right\|},
    \label{eq:2.1-7}
\end{equation}

\noindent where \({\widetilde{e}}_{si}\) and \(e_{ti}\) are
\emph{i\textsuperscript{th}} rows of \({\widetilde{E}}_{s}\ \)and
\emph{E\textsubscript{t}}, respectively. Procrustes analysis can be used
to assess how different two mean vector arrangements are by assessing
mean cosine similarity and normalized residual after alignment. High
\emph{P\textsubscript{cos}} and low \emph{P\textsubscript{res}} indicate
high similarity of two distributions.

\subsection{Mean centroid distance}\label{mcd}

Mean Centroid Distance (MCD), or mean distance of all class embeddings
to their mean class embedding (mean), is a measure of average
cluster size~\cite{mcd}. In LLA it can be computed using
\emph{\textbf{compute\_mcd}} function. Given a matrix of embeddings
\(E\  \in \ R^{N \times n_{d}}\) and corresponding labels
\(y\  \in \ {\{ 1,\ 2,\ ...,\ n_{c}\}}^{N}\), where
\emph{n\textsubscript{c}} is the number of classes, elements of matrix
of means \emph{M} \(\in \ R^{n_{c} \times n_{d}}\) are computed for each
class as

\begin{equation}
    M_{c} = \frac{1}{\left| T_{c} \right|}\sum_{i \in T_{c}}^{}e_{i},\ T_{c} = \left\{ i\ :\ y_{i}\  = \ c \right\}.
    \label{eq:2.2-1}
\end{equation}

\noindent for each label \(c\  \in \ \left\{ 1,\ ...\ ,\ n_{c} \right\}\). The
Euclidean MCD is computed as mean \emph{L2} distance between embeddings
and their corresponding class means as

\begin{equation}
    {MCD}_{euc} = \frac{1}{N}\sum_{i = 1}^{N}{\left\| e_{i}(c)\  - \ m_{i}(c) \right\|_{2}.}
    \label{eq:2.2-2}
\end{equation}

It is advised to use normalized embeddings and means, so
\emph{MCD\textsubscript{euc}} measures mean chord distance on a hypersphere
bound to [0,2] range. Normalized embeddings are also used to compute
cosine MCD bound to [-1,1] range as

\begin{equation}
    {MCD}_{\cos} = \frac{1}{N}\sum_{i = 1}^{N}{(1 - \left\langle e_{i}(c),m_{i}(c) \right\rangle).}
    \label{eq:2.2-3}
\end{equation}

There is an extensive body of work which shows that compact and
well-separated clusters are essential for high NN performance~\cite{arcface,centersloss}. 
Therefore, small MCD, which corresponds to compact clusters, is
generally preferred.

\subsection{Inter class separation}\label{ics}

Inter Class Separation (ICS) assesses the difference between arrangements of class
means in two distributions using Frobenius distance between their Gram
matrices. In LLA it can be computed using
\emph{\textbf{compute\_ics}} function. Given a (source) matrix of means
\emph{M} \(\in \ R^{n_{c} \times n_{d}}\), its Gram matrix \emph{G}
\(\in \ R^{n_{c} \times n_{c}}\) is computed as

\begin{equation}
    G_{M} = \ MM^{\top}.
    \label{eq:2.3-1}
\end{equation}

The same method is used to construct matrix \emph{G\textsubscript{A}} of
a target (reference) matrix \emph{A}~\(\in~\ R^{n_{c} \times n_{d}}\). \emph{ICS} is computed as Frobenius
distance between the Gram matrices

\begin{equation}
    ICS = \left\| G_{M}\  - \ G_{A} \right\|_{F}.
    \label{eq:2.3-2}
\end{equation}

As previously discussed, using vectors without normalization produces
incomparable results. Hence, it is recommended to normalize each Gram
matrix by its own Frobenius norm to obtain ICS values that can be
compared among different models, datasets, and different stages of
training.

Since ICS assesses how one mean embedding vector distribution is similar
to another, it can measure average inter-class distance within one
distribution when class separation in another distribution is known (or
predefined). This method is used in one of Neural Collapse metrics NC2~\cite{nc}.
In this case Gram matrix of an ideal simplex Equiangular
Tight Frame (ETF) is used as the comparison target. It is defined as

\begin{equation}
    {G_{ETF}}_{i,j} = \left\{ \begin{matrix}
        1,\ if\ i = j; \\
        - \frac{1}{n_{c} - 1},\ if\ i \neq j, \\
        \end{matrix} \right.\ 
    \label{eq:2.3-3}
\end{equation}

\noindent for \emph{i, j} \(\in \ \left\{ 1,\ ...\ ,\ n_{c} \right\}\). LLA uses
ETF as the default comparison target when the target matrix
\emph{A} is not provided explicitly. However, equal separation of all
classes (assumed by ETF) is rarely achievable since some set of real
classes is always more similar to some other set of classes~\cite{HAF}. 
Hence, it should only be viewed as an idealized reference.

ICS can also be used to assess the similarity of some embedding
distribution to a set of prototypes taken, for instance, from CLIP~\cite{CLIP,PCL-CLIP}. 
Most importantly, ICS can be used to
measure mean distance between any two embedding distributions, ~\emph{e.g.}
train and test dataset mean embedding vector arrangements, in which case
it can be treated as a measure of generalization gap.

\subsection{Distribution of inductive margins}\label{im}

Whereas MCD and ICS can be used to assess cluster size and mean vector
separation, margins with respect to cosine similarity can shed light on
how well cluster boundaries are separated (or whether clusters overlap). 
In LLA this can be done using
\emph{\textbf{compute\_inductive\_margins}} function. The similarity
matrix \emph{S} \(\in \ R^{N \times n_{c}}\) between all normalized
embeddings and all normalized means is computes as

\begin{equation}
    S\  = \ EM^{\top},
    \label{eq:2.4-1}
\end{equation}

\noindent and per-sample margin is defined as

\begin{equation}
    \delta_{i}\  = S_{i,y_{i}}\  - \ \max_{j \neq y_{i}}S_{i,j},
    \label{eq:2.4-2}
\end{equation}

\noindent where the first term is cosine similarity with the correct class mean,
and the second term is the maximum of cosine similarities with other
means. Equation~(\ref{eq:2.4-2}) is used to compute and plot margin distribution
histograms, which are also characterized by two metrics. The first one
is the mean of all margins computed as

\begin{equation}
    \overline{\delta} = \frac{1}{N}\sum_{i = 1}^{N}\delta_{i}.
    \label{eq:2.4-3}
\end{equation}

When \(\overline{\delta} < 0\) (margin histogram is shifted to the left,
see Appendix B for examples), on average the distance to a wrong mean is
less than the distance to the correct one, and clusters overlap. When
\(\overline{\delta} \cong 0\) (histogram is roughly symmetrical), there
is usually at least one false mean which is the same distance as the
correct one. In this case clusters are not well-separated and model
predictions are inconclusive, with accuracy rarely exceeding 50\%. When
\(\overline{\delta} > 0\) (histogram is shifted to the right), the
correct mean is often the closest with margin proportional to
\(\overline{\delta}\). Therefore, \(\overline{\delta}\) is desired to be
as high as possible.

The second metric is the mean of positive margins which can be written
as

\begin{equation}
    \rho = \frac{1}{N}\sum_{i = 1}^{N}{1\lbrack\delta_{i} >}0\rbrack\,,
    \label{eq:2.4-4}
\end{equation}

\noindent where 1[\(\cdot\)] is the indicator function which returns 1 when
the condition is satisfied. Its value coincides with nearest class mean
(NCM) classifier accuracy~\cite{pattern}. While these two metrics can be used
to assess training quality when applied only to train embeddings, they
can also be used to assess generalization when train or test means are
used with test dataset embeddings. It will be shown in Section~\ref{exp2} that
low generalization accuracy and high test-test \(\rho\) point to a
problem with classification head rather than the encoder.

\section{Experiments}\label{exp}

Two types of experiments are considered in this study, both of which use
ViT-S models. In the first experiment, different checkpoints of the model
trained on 70000 images of train split of Cinic-10~\cite{CIN} (with
Cifar-10 images removed) are tested on 10000 images of the test
split of Cifar-10~\cite{CIF}. Light random augmentation~\cite{aug} is
applied to training data in this experiment. In the second experiment,
two models pretrained on ImageNet-1K (i1k)~\cite{i1k} in~\cite{HTV} and~\cite{second}
are tested on 10000 images of ImageNetV2 (iv2)~\cite{iv2}. It
should be stressed that in both experiments test accuracies are
generalization accuracies, since different (but class-wise compatible)
datasets are used for training and testing. Hence, generalization and
test accuracies are used interchangeably in this paper.

In Tables~\ref{tab:3.1-1} and~\ref{tab:3.2-1} train-test \(\rho\) and \(\overline{\delta}\)
are calculated using train means with test embeddings, and test-test
\(\rho\) is calculated using test means with test embeddings. Train and
test MCD corresponds to cosine MCD calculated using only train and test
embeddings, respectively. Train-test \emph{ICS},
\emph{P\textsubscript{cos}}, and \emph{P\textsubscript{res}} measure the
difference between train and test means, as discussed in Sections~\ref{proc}
and~\ref{ics}. Normalization is used for all embeddings and metrics (where
applicable). All experiments are conducted using Intel(R) Xeon(R) Gold
6230R CPU and a single 40GB NVIDIA A100 GPU.

\subsection{Cinic-cifar experiments}\label{exp1}

\begin{table}[b]
    \caption{Train and test accuracies and embedding distribution
        metrics in cinic-cifar experiment.}\label{tab:3.1-1}
    \begin{tabular}{|l|l|l|l|l|l|l|l|l|l|l|l|}
        \hline
        Exp. & Train & Test & Gen. & Train- & Test- & Train & Test & Train- & Train- & Train- & Train- \\
         & acc. & acc. & gap & test & test  & MCD & MCD & test & test & test & test \\ 
         & & & & \(\rho\) & \(\rho\) & & & ICS & \emph{P\textsubscript{res}} & \emph{P\textsubscript{cos}} & $\overline{\delta}$ \\ \hline
        init & 0.09 & 0.09 & 0 & 0.23 & 0.24 & 0.34 & 0.34 & 0.06 & 0.1 & 0.99 &
        -0.11 \\ \hline
        3 & 0.56 & 0.54 & 0.02 & 0.52 & 0.55 & 0.22 & 0.2 & 0.13 & 0.11 & 0.99 &
        0 \\ \hline
        99 & 0.99 & 0.64 & 0.35 & 0.65 & 0.66 & 0.17 & 0.37 & 0.58 & 0.36 & 0.93
        & 0.18 \\ \hline
        999 & 0.999 & 0.74 & 0.26 & 0.73 & 0.75 & 0.13 & 0.35 & 0.56 & 0.33 &
        0.95 & 0.31 \\ \hline
    \end{tabular}
\end{table}

In this experiment, a randomly initialized model and three checkpoints
of Cinic-10 training are considered. Values of all metrics are presented
in Table~\ref{tab:3.1-1}, and margin histograms can be found in Appendix~\ref{app-B}.
Overall, train and test accuracies show typical trends where model
gradually overfits the training set. However, there are important
insights which can be gained by analyzing the embedding distribution
metrics.

Firstly, the train and test embedding distributions of randomly
initialized model (which is essentially a random nonlinear
transformation) are nearly identical. Accuracies and \(\rho\) are low in
both cases, and \emph{ICS}, \emph{P\textsubscript{res}}, and
\emph{P\textsubscript{cos}} show good alignment between train and test
distributions. This indicates that there is no distinction between train
and test data for the model at this point.

Secondly, at 3\textsuperscript{rd} epoch train and test accuracies are
both poor yet improved compared to random initialization. While the
model is trained only on training data, its performance on test and
train datasets is essentially the same. \emph{P\textsubscript{res}} and
\emph{P\textsubscript{cos}} still show great alignment between embedding 
distributions, yet ICS shows that class means start diverging.

Thirdly, at 99\textsuperscript{th} epoch the model performs nearly
perfectly on train dataset, yet its test accuracy improved only by 10\%
compared to 3\textsuperscript{rd} epoch. Metrics shows that train and test distributions
are now rather different: \emph{P\textsubscript{cos}} has dropped to
0.93 while \emph{P\textsubscript{res}} and \emph{ICS} have increased to
0.36 and 0.58, respectively. Hence, the growth in generalization gap is
accompanied by (or it is a consequence of) the divergence between distributions due to overfitting.

\begin{figure} 
    \centering
    \includegraphics[scale=0.5]{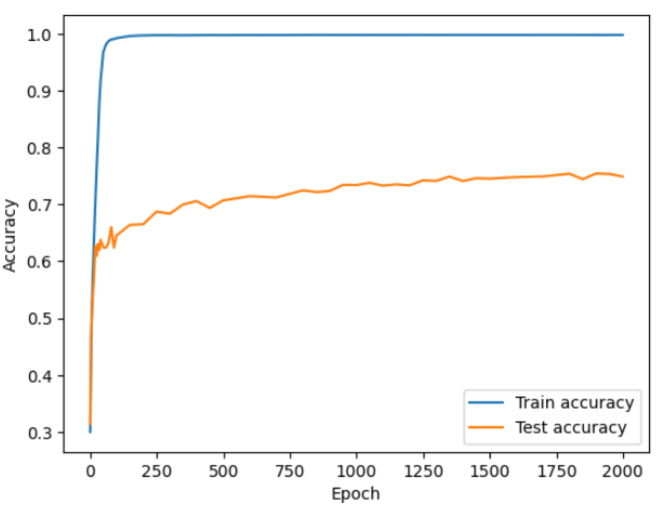}
    \caption{Change in train and test accuracies of ViT-S during training on Cinic-10 and testing on Cifar-10.}
    \label{fig:3.1-1}
\end{figure}

Finally, test accuracy improves by another 10\% between
99\textsuperscript{th} and 999\textsuperscript{th} epochs, while train
accuracy remains saturated. Figure~\ref{fig:3.1-1} shows that this trend persists
throughout training is this experiment. This counterintuitive result can
be attributed to grokking, which has drawn considerable attention in
recent years~\cite{grokking}. In addition, distribution analysis metrics
indicate that train clusters have become more compact (as MCD
decreased), and the difference between distributions has become smaller,
as \emph{P\textsubscript{cos}} has increased to 0.95 while
\emph{P\textsubscript{res}} and \emph{ICS} have decreased to 0.33 and
0.56, respectively. This clearly indicates that ICS,
\emph{P\textsubscript{res}}, and \emph{P\textsubscript{cos}} are
generalization gap indicators. The better the train and test
distributions are aligned, the higher generalization can be expected.

\subsection{I1k-iv2 experiments}\label{exp2}

For this experiments metrics are presented in Table~\ref{tab:3.2-1}, and margin
histograms can be found in Appendix B. Metrics indicate that the
difference between train and test distributions is lower for the first
model, as its ICS and \emph{P\textsubscript{res}} are lower and
\emph{P\textsubscript{cos}} is higher. Since its generalization accuracy
is much higher, this is consistent with the previous observation that
the difference between train and test distributions is a measure of
generalization gap. However, there is another very important observation
to be made. Table~\ref{tab:3.2-1} shows that for both models their test-test
\(\rho\) is much larger than test accuracy. This indicates that the
encoder is trained well (features are representative), but labeling
function transfers poorly to test data.

\begin{figure} 
    \centering
    \includegraphics[scale=0.4]{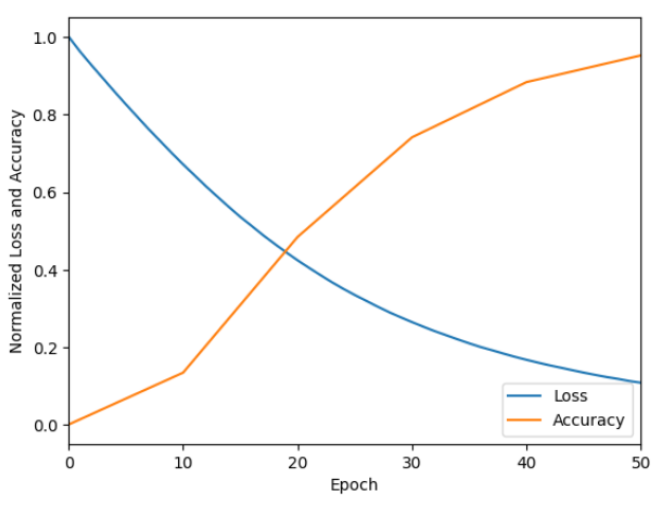}
    \caption{Finetuning a single classification layer on iv2 using
frozen encoder of the second model (with the original classification head removed).}
    \label{fig:3.2-1}
\end{figure}

As discussed in Section~\ref{im}, high test-test \(\rho\) means that
embeddings are distributed sufficiently well to be classified by NCM
classifier correctly. In other words, a single classification layer
could potentially be trained on test dataset using frozen encoder (with
the original classification layer removed) to obtain high test accuracy.
This was verified by training a single classification layer on iv2 with
frozen encoder of the second model and obtaining 95\% accuracy in 50
epochs (see Figure~\ref{fig:3.2-1}). This verifies that the embedding clusters are
sufficiently separated for classification to be possible, but clusters
are not in places where the original labeling function (classification
layer) expects them to be. The question remains how this insight can be
used to improve the original model, since training on test dataset is
prohibited. Nevertheless, this experiment clearly shows that classifier
finetuning is sufficient to achieve high accuracy, which is
computationally much cheaper and faster than finetuning the whole model.

Another insight is related to the way in which the second model is
failing. Since its train-test \(\overline{\delta} \cong 0\), any random
embedding is likely to be equidistant to at least two class means, and
the model is guessing between several almost identical candidates. This
is most likely to happen to semantically similar classes such as dog
breeds, snake species, etc. The same situation was observed for the
3\textsuperscript{rd} epoch in the previous experiment. Hence,
increasing the distance between similar class clusters can significantly
improve the second model's performance. This can be done using loss
functions which explicitly optimize inter-class margins~\cite{arcface}.

\begin{table}
    \caption{Train and test accuracies and embedding distribution
        metrics in i1k-iv2 experiment.}\label{tab:3.2-1}
    \begin{tabular}{|l|l|l|l|l|l|l|l|l|l|l|l|}
        \hline
        Model & Train & Test & Gen. & Train- & Test- & Train & Test & Train- & Train- & Train- & Train- \\
         & acc. & acc. & gap & test & test  & MCD & MCD & test & test & test & test \\ 
         & & & & \(\rho\) & \(\rho\) & & & ICS & \emph{P\textsubscript{res}} & \emph{P\textsubscript{cos}} & $\overline{\delta}$ \\ \hline
        First & 0.88 & 0.82 & 0.06 & 0.8 & 0.94 & 0.31 & 0.24 & 0.29 & 0.37 &
        0.93 & 0.11 \\ \hline
        Second & 0.83 & 0.56 & 0.27 & 0.55 & 0.96 & 0.56 & 0.48 & 0.46 & 0.57 &
        0.84 & 0.01 \\ \hline
    \end{tabular}
\end{table}

\section{Conclusions}\label{conclusions}

This paper studies the applicability of four distribution analysis
metrics to study generalization of NNs. Firstly, it is shown that the
moment train and test distributions diverge corresponds to the moment
when generalization gap starts growing. Secondly, it is shown that ICS
and Procrustes metrics are clear measures of generalization gap, as
higher similarity between train and test embedding distributions
corresponds to higher generalization accuracy. High test-test \(\rho\)
and low generalization accuracy are indicative of well-trained encoder
and poor transfer of labeling function (classification layer), which is
verified by training a single classification layer using frozen encoder
to achieve higher accuracy. These metrics provide vital information
which cannot be obtained from geometric analysis. When combined,
geometric and embedding distribution metrics constitute an important set
of tools provided by LLA library, which allow to probe NN performance
beyond typical analysis of loss and accuracy values.

\section*{Acknowledgement}\label{acknowledgement}

The author would like to thank his colleagues Dr Anton Raskovalov, Dr
Igor Netay, and Ilya Androsov for fruitful discussions, and Vasily
Dolmatov for discussions and project supervision.

\bibliographystyle{IEEEtran}
\bibliography{IEEEabrv,ms}

\begin{thebibliography}{10}
\providecommand{\url}[1]{#1}
\csname url@samestyle\endcsname
\providecommand{\newblock}{\relax}
\providecommand{\bibinfo}[2]{#2}
\providecommand{\BIBentrySTDinterwordspacing}{\spaceskip=0pt\relax}
\providecommand{\BIBentryALTinterwordstretchfactor}{4}
\providecommand{\BIBentryALTinterwordspacing}{\spaceskip=\fontdimen2\font plus
\BIBentryALTinterwordstretchfactor\fontdimen3\font minus
  \fontdimen4\font\relax}
\providecommand{\BIBforeignlanguage}[2]{{%
\expandafter\ifx\csname l@#1\endcsname\relax
\typeout{** WARNING: IEEEtran.bst: No hyphenation pattern has been}%
\typeout{** loaded for the language `#1'. Using the pattern for}%
\typeout{** the default language instead.}%
\else
\language=\csname l@#1\endcsname
\fi
#2}}
\providecommand{\BIBdecl}{\relax}
\BIBdecl

\bibitem{gensurv}
\BIBentryALTinterwordspacing
C.~Rohlfs, ``Generalization in neural networks: A broad survey,''
  \emph{Neurocomputing}, vol. 611, p. 128701, 2025. [Online]. Available:
  \url{https://www.sciencedirect.com/science/article/pii/S0925231224014723}
\BIBentrySTDinterwordspacing

\bibitem{LLO}
\BIBentryALTinterwordspacing
H.~Li, Z.~Xu, G.~Taylor, C.~Studer, and T.~Goldstein, ``Visualizing the loss
  landscape of neural nets,'' 2018. [Online]. Available:
  \url{https://arxiv.org/abs/1712.09913}
\BIBentrySTDinterwordspacing

\bibitem{first}
\BIBentryALTinterwordspacing
N.~Gabdullin, ``Investigating generalization capabilities of neural networks by
  means of loss landscapes and hessian analysis,'' 2024. [Online]. Available:
  \url{https://arxiv.org/abs/2412.10146}
\BIBentrySTDinterwordspacing

\bibitem{4H}
\BIBentryALTinterwordspacing
S.~Fort and S.~Ganguli, ``Emergent properties of the local geometry of neural
  loss landscapes,'' 2019. [Online]. Available:
  \url{https://arxiv.org/abs/1910.05929}
\BIBentrySTDinterwordspacing

\bibitem{PyH}
\BIBentryALTinterwordspacing
Z.~Yao, A.~Gholami, K.~Keutzer, and M.~Mahoney, ``Pyhessian: Neural networks
  through the lens of the hessian,'' 2020. [Online]. Available:
  \url{https://arxiv.org/abs/1912.07145}
\BIBentrySTDinterwordspacing

\bibitem{second}
\BIBentryALTinterwordspacing
N.~Gabdullin, ``The effects of hessian eigenvalue spectral density type on the
  applicability of hessian analysis to generalization capability assessment of
  neural networks,'' 2025. [Online]. Available:
  \url{https://arxiv.org/abs/2504.17618}
\BIBentrySTDinterwordspacing

\bibitem{VT}
\BIBentryALTinterwordspacing
A.~Dosovitskiy, L.~Beyer, A.~Kolesnikov, D.~Weissenborn, X.~Zhai,
  T.~Unterthiner, M.~Dehghani, M.~Minderer, G.~Heigold, S.~Gelly, J.~Uszkoreit,
  and N.~Houlsby, ``An image is worth 16x16 words: Transformers for image
  recognition at scale,'' 2021. [Online]. Available:
  \url{https://arxiv.org/abs/2010.11929}
\BIBentrySTDinterwordspacing

\bibitem{proc}
J.~C. Gower, ``Generalized {P}rocrustes analysis,'' \emph{Psychometrika},
  vol.~40, no.~1, pp. 33--51, 1975.

\bibitem{mcd}
D.~L. Davies and D.~W. Bouldin, ``A cluster separation measure,'' \emph{IEEE
  Transactions on Pattern Analysis and Machine Intelligence}, vol. PAMI-1,
  no.~2, pp. 224--227, 1979.

\bibitem{arcface}
\BIBentryALTinterwordspacing
J.~Deng, J.~Guo, J.~Yang, N.~Xue, I.~Kotsia, and S.~Zafeiriou, ``Arcface:
  Additive angular margin loss for deep face recognition,'' \emph{IEEE
  Transactions on Pattern Analysis and Machine Intelligence}, vol.~44, no.~10,
  p. 5962–5979, Oct. 2022. [Online]. Available:
  \url{http://dx.doi.org/10.1109/TPAMI.2021.3087709}
\BIBentrySTDinterwordspacing

\bibitem{centersloss}
Y.~Wen, K.~Zhang, Z.~Li, and Y.~Qiao, ``A discriminative feature learning
  approach for deep face recognition,'' in \emph{Computer Vision -- ECCV 2016},
  B.~Leibe, J.~Matas, N.~Sebe, and M.~Welling, Eds.\hskip 1em plus 0.5em minus
  0.4em\relax Cham: Springer International Publishing, 2016, pp. 499--515.

\bibitem{nc}
\BIBentryALTinterwordspacing
V.~Papyan, X.~Y. Han, and D.~L. Donoho, ``Prevalence of neural collapse during
  the terminal phase of deep learning training,'' \emph{Proceedings of the
  National Academy of Sciences}, vol. 117, no.~40, p. 24652–24663, Sept 2020.
  [Online]. Available: \url{http://dx.doi.org/10.1073/pnas.2015509117}
\BIBentrySTDinterwordspacing

\bibitem{HAF}
T.~Liang and J.~Davis, ``Inducing neural collapse to a fixed hierarchy-aware
  frame for reducing mistake severity,'' in \emph{Proceedings of the IEEE/CVF
  International Conference on Computer Vision (ICCV)}, 2023, pp. 1443--1452.

\bibitem{CLIP}
\BIBentryALTinterwordspacing
A.~Radford, J.~W. Kim, C.~Hallacy, A.~Ramesh, G.~Goh, S.~Agarwal, G.~Sastry,
  A.~Askell, P.~Mishkin, J.~Clark, G.~Krueger, and I.~Sutskever, ``Learning
  transferable visual models from natural language supervision,'' 2021.
  [Online]. Available: \url{https://arxiv.org/abs/2103.00020}
\BIBentrySTDinterwordspacing

\bibitem{PCL-CLIP}
\BIBentryALTinterwordspacing
J.~Li and X.~Gong, ``Prototypical contrastive learning-based clip fine-tuning
  for object re-identification,'' 2026. [Online]. Available:
  \url{https://arxiv.org/abs/2310.17218}
\BIBentrySTDinterwordspacing

\bibitem{pattern}
R.~O. Duda, P.~E. Hart, and D.~G. Stork, \emph{Pattern Classification},
  2nd~ed.\hskip 1em plus 0.5em minus 0.4em\relax John Wiley \& Sons, 2001.

\bibitem{CIN}
\BIBentryALTinterwordspacing
L.~N. Darlow, E.~J. Crowley, A.~Antoniou, and A.~J. Storkey, ``Cinic-10 is not
  imagenet or cifar-10,'' 2018. [Online]. Available:
  \url{https://arxiv.org/abs/1810.03505}
\BIBentrySTDinterwordspacing

\bibitem{CIF}
\BIBentryALTinterwordspacing
A.~Krizhevsky and G.~Hinton, ``Learning multiple layers of features from tiny
  images,'' University of Toronto, Toronto, Ontario, Tech. Rep.~0, 2009.
  [Online]. Available:
  \url{https://www.cs.toronto.edu/~kriz/learning-features-2009-TR.pdf}
\BIBentrySTDinterwordspacing

\bibitem{aug}
\BIBentryALTinterwordspacing
E.~D. Cubuk, B.~Zoph, J.~Shlens, and Q.~V. Le, ``Randaugment: Practical
  automated data augmentation with a reduced search space,'' 2019. [Online].
  Available: \url{https://arxiv.org/abs/1909.13719}
\BIBentrySTDinterwordspacing

\bibitem{i1k}
J.~Deng, W.~Dong, R.~Socher, L.-J. Li, K.~Li, and L.~Fei-Fei, ``Imagenet: A
  large-scale hierarchical image database,'' in \emph{2009 IEEE Conference on
  Computer Vision and Pattern Recognition}, 2009, pp. 248--255.

\bibitem{HTV}
\BIBentryALTinterwordspacing
A.~Steiner, A.~Kolesnikov, X.~Zhai, R.~Wightman, J.~Uszkoreit, and L.~Beyer,
  ``How to train your vit? data, augmentation, and regularization in vision
  transformers,'' 2022. [Online]. Available:
  \url{https://arxiv.org/abs/2106.10270}
\BIBentrySTDinterwordspacing

\bibitem{iv2}
\BIBentryALTinterwordspacing
B.~Recht, R.~Roelofs, L.~Schmidt, and V.~Shankar, ``Do imagenet classifiers
  generalize to imagenet?'' 2019. [Online]. Available:
  \url{https://arxiv.org/abs/1902.10811}
\BIBentrySTDinterwordspacing

\bibitem{grokking}
\BIBentryALTinterwordspacing
A.~Power, Y.~Burda, H.~Edwards, I.~Babuschkin, and V.~Misra, ``Grokking:
  Generalization beyond overfitting on small algorithmic datasets,'' 2022.
  [Online]. Available: \url{https://arxiv.org/abs/2201.02177}
\BIBentrySTDinterwordspacing

\end{thebibliography}

\newpage
\appendix
\renewcommand\thefigure{\thesection.\arabic{figure}}    
\section{Appendix A}
\label{app-A}
\setcounter{figure}{0}  

\begin{figure}[ht]
	\centering
	\includegraphics[scale=0.5]{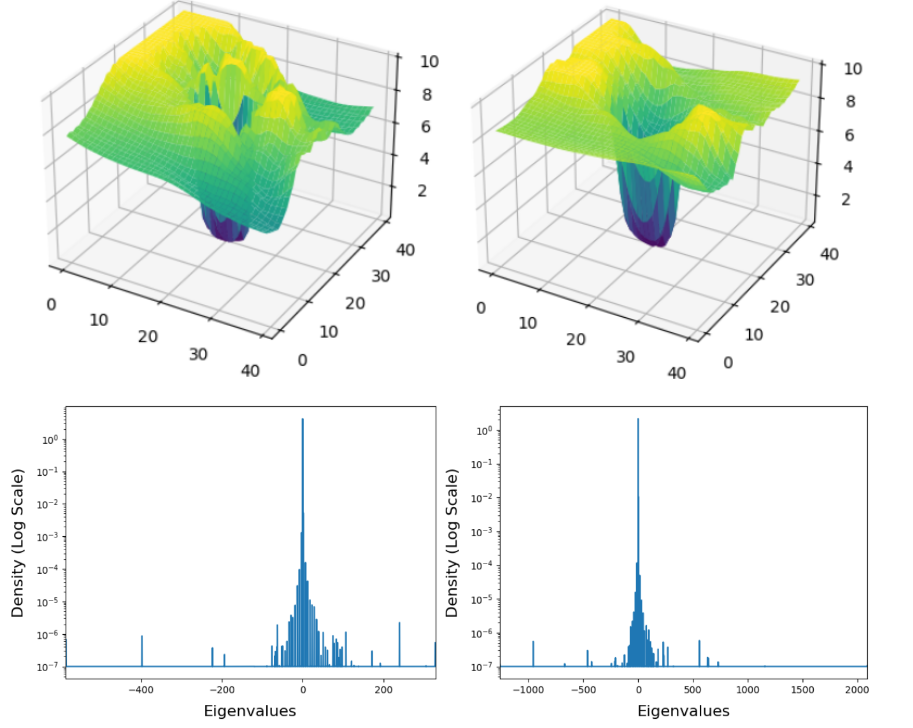} 
	\caption{First model loss landscapes for i1k (top-left), iv2
        (top-right), and HESD for i1k (bottom-left) and iv2 (bottom-right).
        Landscapes suggest low generalization gap, which is correct. Note that
        Hessian generalization criteria are not applicable due to mostly
        negative (MN) type of HESD~\cite{second}.}
	\label{fig:A1}
\end{figure}

\begin{figure}
	\centering
	\includegraphics[scale=0.5]{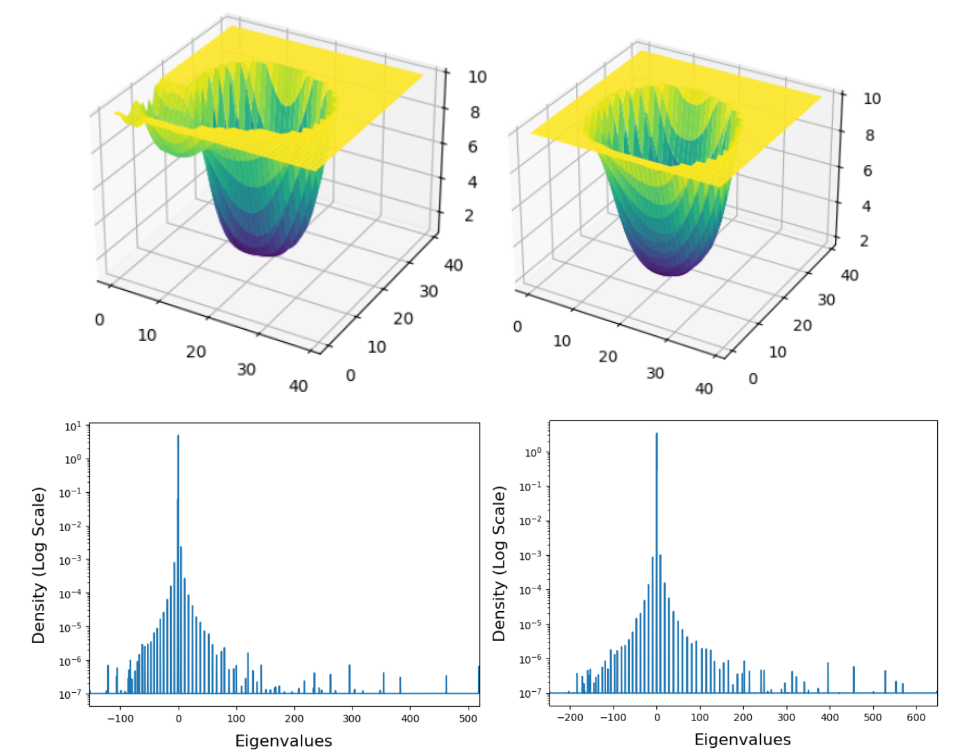} 
	\caption{Second model loss landscapes for i1k (top-left), iv2 (top-right),
        and HESD for i1k (bottom-left) and iv2 (bottom-right). Landscapes and
        Hessian criteria point at good geometry and do not suggest poor generalization, 
        but fail to assess generalization gap size.}
	\label{fig:A2}
\end{figure}

Loss landscapes and HESD histograms of studied ViT-S models calculated
on i1k and iv2 are shown in Figures~\ref{fig:A1} and~\ref{fig:A2}, respectively. 
This
example shows that geometric analysis does not always produce
conclusive results~\cite{second}. In both cases there is no drastic
difference between train and test landscapes, so good
generalization can be expected for both models. Whereas the first model has Mostly Negative
(MN-)HESD which makes Hessian generalization criteria inapplicable,
Hessian criteria values of the second model
\(\mathrm{\Delta}r_{e}\)=1.31 and \(\mathrm{\Delta}K_{Hn}\)=1.12
identify that the model does generalize (and 56\% generalization
accuracy is not a bad result), but cannot definitely state whether
generalization gap can be reduced further~\cite{second}. Hence, geometric
analysis alone cannot explain the difference in generalization
capabilities of these two models.

\newpage
\section{Appendix B}
\label{app-B}
\setcounter{figure}{0}  

\begin{figure}[ht]
	\centering
	\includegraphics[scale=0.5]{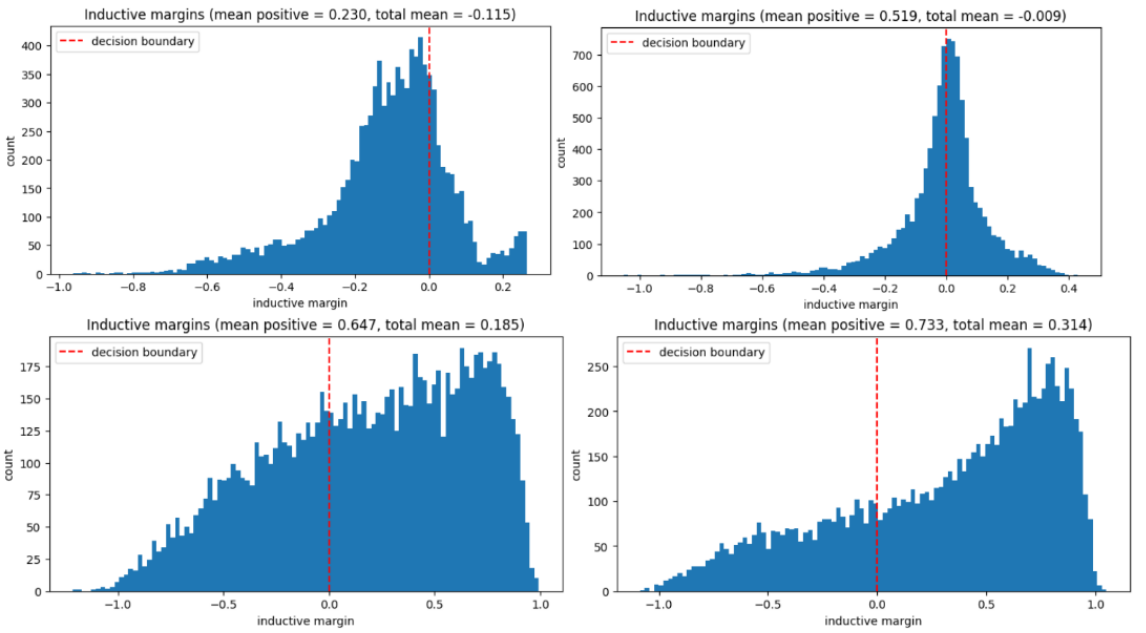} 
	\caption{Inductive margin histograms in cinic-cifar experiment
        corresponding to random initialization (top-left), 3 epoch (top-right),
        99 epoch (bottom-left), and 999 epoch (bottom-right).}
	\label{fig:B1}
\end{figure}

\begin{figure}[ht]
	\centering
	\includegraphics[scale=0.5]{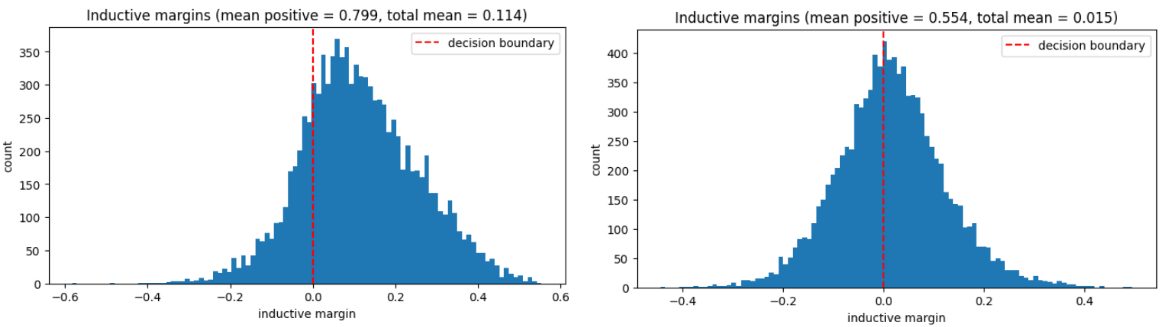} 
	\caption{Inductive margin histograms in i1k-iv2 experiment
        corresponding to the first (left) and the second (right) models.}
	\label{fig:B2}
\end{figure}

\end{document}